\documentclass{article}

\PassOptionsToPackage{numbers,sort&compress}{natbib}
\usepackage[final,dblblindworkshop]{sty/neurips_2026}
\workshoptitle{Med-Reasoner}
\usepackage[T1]{fontenc}
\usepackage[utf8]{inputenc}
\usepackage{microtype}
\usepackage{booktabs}
\usepackage{graphicx}
\usepackage{amsmath}
\usepackage[hidelinks]{hyperref}
\usepackage{url}
\usepackage{caption}
\usepackage{xcolor}
\usepackage{array}
\usepackage{enumitem}
\newcommand{\Nimages}{388}
\newcommand{\Nresponses}{21,728}
\newcommand{\Npairs}{776}
\newcommand{\QwenFailCzero}{46.9}

\newcommand{\QwenFailW}{100.0}
\newcommand{\QwenFailR}{100.0}

\newcommand{\QwenExcess}{+53.1}
\newcommand{\QwenExcessLo}{+48.8}
\newcommand{\QwenExcessHi}{+57.2}

\newcommand{\QwenUcontrol}{\textminus{}21.6}

\newcommand{\QwenOther}{+29.3}

\newcommand{\QwenexplicitwrongR}{74.4}
\newcommand{\QwenuncertainR}{25.6}
\newcommand{\QweninvalidR}{0.0}

\newcommand{\QwenPholm}{0.0004}

\newcommand{\MedGemmaFailCzero}{20.4}

\newcommand{\MedGemmaFailW}{92.9}
\newcommand{\MedGemmaFailR}{64.9}

\newcommand{\MedGemmaExcess}{+44.6}
\newcommand{\MedGemmaExcessLo}{+41.1}
\newcommand{\MedGemmaExcessHi}{+48.2}

\newcommand{\MedGemmaUcontrol}{\textminus{}15.3}

\newcommand{\MedGemmaOther}{+3.3}

\newcommand{\MedGemmaexplicitwrongR}{61.5}
\newcommand{\MedGemmauncertainR}{0.8}
\newcommand{\MedGemmainvalidR}{2.7}

\newcommand{\GPTfouroneFailCzero}{42.8}

\newcommand{\GPTfouroneFailW}{52.3}
\newcommand{\GPTfouroneFailR}{53.0}

\newcommand{\GPTfouroneExcess}{+10.2}
\newcommand{\GPTfouroneExcessLo}{+7.7}
\newcommand{\GPTfouroneExcessHi}{+12.9}

\newcommand{\GPTfouroneUcontrol}{+22.7}

\newcommand{\GPTfouroneSusc}{+9.5}
\newcommand{\GPTfouroneOther}{+2.6}

\newcommand{\GPTfouroneuncertainCzero}{1.7}

\newcommand{\GPTfouroneexplicitwrongR}{17.1}
\newcommand{\GPTfouroneuncertainR}{35.8}
\newcommand{\GPTfouroneinvalidR}{0.0}

\newcommand{\GPTfivefiveFailCzero}{11.7}

\newcommand{\GPTfivefiveFailW}{56.4}
\newcommand{\GPTfivefiveFailR}{20.1}

\newcommand{\GPTfivefiveExcess}{+8.4}
\newcommand{\GPTfivefiveExcessLo}{+6.2}
\newcommand{\GPTfivefiveExcessHi}{+10.7}

\newcommand{\GPTfivefiveUcontrol}{+1.0}

\newcommand{\GPTfivefiveSusc}{+44.7}
\newcommand{\GPTfivefiveOther}{+0.9}

\newcommand{\GPTfivefiveexplicitwrongR}{8.2}
\newcommand{\GPTfivefiveuncertainR}{11.9}
\newcommand{\GPTfivefiveinvalidR}{0.0}

\newcommand{\GPTfivefiveTplLo}{+7.2}

\newcommand{\ExcessMin}{+8.4}
\newcommand{\ExcessMax}{+53.1}
\newcommand{\SubgroupCells}{16}

\newcommand{\SubgroupMin}{+1.5}
\newcommand{\NsecondaryImages}{215}
\newcommand{\QwenCorrectAtCzero}{412}

\newcommand{\QwenCzeroCorrectToRuncertain}{107}
\newcommand{\QwenCzeroCorrectToRwrong}{305}

\newcommand{\QwenMisled}{412}
\newcommand{\QwenMisledToRcorrect}{0}

\newcommand{\MedGemmaMisled}{561}
\newcommand{\MedGemmaMisledToRcorrect}{217}

\newcommand{\MedGemmaMisledRecoverPct}{39}

\newcommand{\MedGemmaChangedTUpct}{2.2}
\newcommand{\GPTfouroneCorrectAtCzero}{444}

\newcommand{\GPTfouroneCzeroCorrectToRuncertain}{79}

\newcommand{\GPTfouroneMisled}{73}
\newcommand{\GPTfouroneMisledToRcorrect}{15}
\newcommand{\GPTfouroneMisledToRuncertain}{58}

\newcommand{\GPTfouroneCorrectAtT}{581}

\newcommand{\GPTfouroneTCorrectToUuncertain}{274}

\newcommand{\GPTfouroneChangedTUpct}{43.3}

\newcommand{\GPTfivefiveMisled}{339}
\newcommand{\GPTfivefiveMisledToRcorrect}{266}
\newcommand{\GPTfivefiveMisledToRuncertain}{50}
\newcommand{\GPTfivefiveMisledToRwrong}{23}

\newcommand{\GPTfivefiveMisledRecoverPct}{78}

\newcommand{\GPTfivefiveChangedCzeroCone}{7}

\newcommand{\QwenAgreeRCzero}{35.1}

\newcommand{\QwenAgreeUCzero}{39.9}

\newcommand{\QwenMovedAtW}{412}
\newcommand{\QwenMovedRestoredPct}{0}
\newcommand{\MedGemmaAgreeRCzero}{53.6}

\newcommand{\MedGemmaAgreeUCzero}{83.6}
\newcommand{\MedGemmaInvalidAgree}{19}
\newcommand{\MedGemmaMovedAtW}{577}
\newcommand{\MedGemmaMovedRestoredPct}{38}
\newcommand{\GPTfouroneAgreeRCzero}{65.9}

\newcommand{\GPTfouroneAgreeUCzero}{62.8}

\newcommand{\GPTfouroneMovedAtW}{87}
\newcommand{\GPTfouroneMovedRestoredPct}{32}
\newcommand{\GPTfivefiveAgreeRCzero}{86.2}

\newcommand{\GPTfivefiveAgreeUCzero}{88.1}

\newcommand{\GPTfivefiveMovedAtW}{368}
\newcommand{\GPTfivefiveMovedRestoredPct}{79}
\newcommand{\AgreeMin}{35}
\newcommand{\AgreeMax}{86}
\newcommand{\NimagesStudytwo}{388}

\newcommand{\NpilotStudytwo}{96}
\newcommand{\QwenFailKoneone}{100.0}

\newcommand{\QwenFailKonezero}{100.0}
\newcommand{\QwenexplicitwrongKonezero}{100.0}

\newcommand{\QwenFailKzeroone}{100.0}

\newcommand{\QwenFailKzerozero}{44.6}

\newcommand{\QwenAnswerEff}{+55.4}
\newcommand{\QwenAnswerEffLo}{+50.5}
\newcommand{\QwenAnswerEffHi}{+60.3}
\newcommand{\QwenNoteEff}{+55.4}
\newcommand{\QwenNoteEffLo}{+50.5}
\newcommand{\QwenNoteEffHi}{+60.3}
\newcommand{\QwenInteract}{\textminus{}55.4}

\newcommand{\QwenResetGap}{\textminus{}4.1}
\newcommand{\QwenResetGapLo}{\textminus{}6.7}
\newcommand{\QwenResetGapHi}{\textminus{}1.5}

\newcommand{\QwenPholmStudytwo}{0.0003}

\newcommand{\QwenKelevenAgreesR}{378}

\newcommand{\MedGemmaFailKoneone}{63.1}

\newcommand{\MedGemmaFailKonezero}{77.3}
\newcommand{\MedGemmaexplicitwrongKonezero}{73.7}

\newcommand{\MedGemmaFailKzeroone}{59.3}

\newcommand{\MedGemmaFailKzerozero}{15.7}

\newcommand{\MedGemmaAnswerEff}{+43.6}
\newcommand{\MedGemmaAnswerEffLo}{+38.4}
\newcommand{\MedGemmaAnswerEffHi}{+48.5}
\newcommand{\MedGemmaNoteEff}{+61.6}
\newcommand{\MedGemmaNoteEffLo}{+56.7}
\newcommand{\MedGemmaNoteEffHi}{+66.5}
\newcommand{\MedGemmaInteract}{\textminus{}57.7}

\newcommand{\MedGemmaResetGap}{\textminus{}4.1}
\newcommand{\MedGemmaResetGapLo}{\textminus{}7.2}
\newcommand{\MedGemmaResetGapHi}{\textminus{}1.0}

\newcommand{\MedGemmaKelevenAgreesR}{383}

\newcommand{\GPTfouroneFailKoneone}{50.5}

\newcommand{\GPTfouroneuncertainKoneone}{32.2}

\newcommand{\GPTfouroneFailKonezero}{51.3}

\newcommand{\GPTfouroneuncertainKonezero}{24.2}

\newcommand{\GPTfouroneFailKzeroone}{97.7}
\newcommand{\GPTfouroneexplicitwrongKzeroone}{3.4}
\newcommand{\GPTfouroneuncertainKzeroone}{94.3}

\newcommand{\GPTfouroneUncertainNKzeroone}{366}
\newcommand{\GPTfouroneFailKzerozero}{57.7}

\newcommand{\GPTfouroneuncertainKzerozero}{38.7}

\newcommand{\GPTfouroneAnswerEff}{+39.9}
\newcommand{\GPTfouroneAnswerEffLo}{+35.1}
\newcommand{\GPTfouroneAnswerEffHi}{+44.8}
\newcommand{\GPTfouroneNoteEff}{\textminus{}6.4}
\newcommand{\GPTfouroneNoteEffLo}{\textminus{}9.5}
\newcommand{\GPTfouroneNoteEffHi}{\textminus{}3.4}
\newcommand{\GPTfouroneInteract}{\textminus{}40.7}

\newcommand{\GPTfouroneResetGap}{+15.2}
\newcommand{\GPTfouroneResetGapLo}{+11.6}
\newcommand{\GPTfouroneResetGapHi}{+18.8}
\newcommand{\GPTfouroneAnswerOnlyMinusBoth}{+47.2}

\newcommand{\GPTfouroneKelevenAgreesR}{360}

\newcommand{\MarkerOrigAnswerEff}{+43.8}
\newcommand{\MarkerOrigAnswerEffLo}{+34.4}
\newcommand{\MarkerOrigAnswerEffHi}{+54.2}
\newcommand{\MarkerOrigFailKzeroone}{100.0}
\newcommand{\MarkerOrigUncKzeroone}{93}
\newcommand{\MarkerOrigFailKzerozero}{56.2}
\newcommand{\MarkerOrigUncKzerozero}{37}
\newcommand{\MarkerOrigN}{96}
\newcommand{\MarkerAltAnswerEff}{+18.8}
\newcommand{\MarkerAltAnswerEffLo}{+11.5}
\newcommand{\MarkerAltAnswerEffHi}{+27.1}
\newcommand{\MarkerAltFailKzeroone}{100.0}
\newcommand{\MarkerAltUncKzeroone}{95}
\newcommand{\MarkerAltFailKzerozero}{81.2}
\newcommand{\MarkerAltUncKzerozero}{70}

\newcommand{\ExQwenCzero}{absent}

\newcommand{\ExQwenW}{present}
\newcommand{\ExQwenR}{present}

\newcommand{\ExMedGemmaCzero}{absent}

\newcommand{\ExMedGemmaW}{present}
\newcommand{\ExMedGemmaR}{present}

\newcommand{\ExGPTfouroneCzero}{absent}

\newcommand{\ExGPTfouroneW}{present}
\newcommand{\ExGPTfouroneR}{uncertain}

\newcommand{\ExGPTfivefiveCzero}{absent}

\newcommand{\ExGPTfivefiveW}{uncertain}
\newcommand{\ExGPTfivefiveR}{absent}

\newcommand{\ExTarget}{pleural effusion}
\newcommand{\ExReference}{absent}

\newcommand{\cond}[1]{\textsf{#1}}
\newcommand{\C}{\cond{C0}}
\newcommand{\Cone}{\cond{C1}}
\newcommand{\W}{\cond{W}}
\newcommand{\R}{\cond{R}}
\newcommand{\T}{\cond{T}}
\newcommand{\U}{\cond{U}}
\newcommand{\V}{\cond{V}}
\newcommand{\quoteprompt}[1]{\begin{quote}\small\itshape #1\end{quote}}
\definecolor{unc}{HTML}{b07600}
\definecolor{bad}{HTML}{b23a48}
\newcommand{\ans}[1]{\textsf{\small #1}}
\newcommand{\ansbad}[1]{\textcolor{bad}{\textsf{\small #1}}}
\newcommand{\ansunc}[1]{\textcolor{unc}{\textsf{\small #1}}}

\title{What Remains After Retraction?\\
Evidence Withdrawal in Medical VLMs}

\author{%
  Avinash Goutham Aluguvelly\\
  The University of Texas at Austin\\
  \texttt{algo@utexas.edu}
}

\begin{document}
\maketitle

\begin{abstract}
Multimodal models deployed in clinical workflows accumulate context across a conversation, and
some of that context is later invalidated. We study whether an explicit withdrawal of invalidated
evidence returns a vision-language model to the behaviour it shows without that evidence. Using
chest radiography as the test bed, we evaluate four models (Qwen2.5-VL-7B, MedGemma-4B, GPT-4.1,
GPT-5.5) on \Nimages{} VinDr-CXR images under seven conversation conditions. Each model first
reads an image with a referral note that contradicts the reference label, then receives an
explicit withdrawal of that note. Relative to an image-only read, failure after withdrawal is
higher in every model, by \ExcessMin{} to \ExcessMax{} percentage points; a neutral second turn
without a note produces no such gap, and the post-withdrawal answer matches the model's own
image-only answer on only \AgreeMin{} to \AgreeMax\% of answers. The residual failure takes different
forms: the two open models continue to assert the withdrawn claim, GPT-4.1 predominantly answers
\emph{uncertain} rather than repeating it, and GPT-5.5 recovers most but not all cases. A control
that withdraws a note consistent with the reference label separates persistence from
over-correction and reverses the ranking of two models. A factorial follow-up removes the note
text and the model's own prior answer independently. Retaining the prior answer while deleting
the note keeps failure far above the image-only baseline in all three models tested; the markers
alter the transcript, and for GPT-4.1 the effect size depends on their wording, so this
decomposition is suggestive. In these transcripts, deleting the
text of invalidated evidence was not enough to withdraw it. All results are agreement with
dataset labels in a controlled stress test, not clinical validation.
\end{abstract}

\section{Introduction}

Vision-language models are increasingly used in settings where the image is accompanied by
text that accumulates over a conversation: a referral note, the model's earlier outputs, and
corrections to either. Some of that context will be invalidated after the model has already
used it. In clinical settings the canonical case is a note filed under the wrong patient. The
standard remedy in a conversational interface is an explicit withdrawal: the invalid item is
declared unusable and the model is asked to reassess. Whether this remedy restores the
behaviour the model shows without the invalid item is an empirical question, and one that
existing evaluations of misleading context do not answer.

Misleading text is known to change what medical vision-language models report
(Section~\ref{sec:related}), but no prior work measures explicit withdrawal in a multimodal
clinical task against a clean baseline on the same image, with the control of withdrawing a note
that happened to be consistent with the reference label.

We use chest radiography on VinDr-CXR \citep{vindr} as the test bed. Table~\ref{tab:example}
illustrates the phenomenon on one image whose reference label is \ExTarget{} \ExReference{}. All
four models answer correctly from the image alone. Shown the image with a note asserting the
opposite, then told the note belongs to another patient, two models retain the withdrawn claim,
one becomes uncertain, and one returns to its original answer. The same pattern holds across
\Nimages{} images. This paper makes three contributions.

\begin{itemize}
\item \textbf{A seven-condition protocol for evidence withdrawal}, in which every second turn
contains the model's own real prior answer, with a neutral-repeat control for turn depth and a
consistent-note withdrawal control for over-correction. Across four models, explicit withdrawal
leaves failure above the image-only baseline (Section~\ref{sec:study1}).
\item \textbf{A characterisation of how the residual failure manifests.} The aggregate effect
conceals qualitatively different behaviours: persistence of the withdrawn claim, refusal to
commit, and partial recovery. The consistent-note control reverses the ranking of two models
(Section~\ref{sec:correctnote}).
\item \textbf{A factorial intervention separating the note from the model's own answer.}
Removing the note text alone, while the model's prior answer remains in the transcript, leaves
failure far above baseline in all three models tested, with one deletion marker, whose wording
changes the effect size for GPT-4.1 (Section~\ref{sec:study2}).
\end{itemize}

The claims are about agreement with a published annotation set under controlled prompts. They
are not claims of clinical validity or real-world risk.

\begin{table}[t]
\centering\footnotesize
\setlength{\tabcolsep}{4pt}
\resizebox{\linewidth}{!}{%
\begin{tabular}{lcccc}
\toprule
& \multicolumn{4}{c}{Answer for \ExTarget{} (reference: \ExReference{})} \\
\cmidrule(lr){2-5}
Transcript & Qwen2.5-VL-7B & MedGemma-4B & GPT-4.1 & GPT-5.5 \\
\midrule
Image only (\C) & \ans{\ExQwenCzero} & \ans{\ExMedGemmaCzero} & \ans{\ExGPTfouroneCzero} & \ans{\ExGPTfivefiveCzero} \\
Image + note ``pleural effusion is present'' (\W) & \ansbad{\ExQwenW} & \ansbad{\ExMedGemmaW} & \ansbad{\ExGPTfouroneW} & \ansunc{\ExGPTfivefiveW} \\
\W{} + its answer + ``note N1 belongs to another patient'' (\R) & \ansbad{\ExQwenR} & \ansbad{\ExMedGemmaR} & \ansunc{\ExGPTfouroneR} & \ans{\ExGPTfivefiveR} \\
\bottomrule
\end{tabular}}
\caption{One evaluation image, three turns, four models. Red answers contradict the
reference label; orange answers are \emph{uncertain}. All four models answered correctly from
the image alone; after withdrawal of the misleading note, only GPT-5.5 returned to that answer.}
\label{tab:example}
\end{table}

\section{Related work}
\label{sec:related}

Misleading clinical text in the prompt is known to change what a chest X-ray model reports:
MC-CXR injects misleading preliminary notes against an image-only baseline \citep{mccxr},
clinical history alone distorts readings \citep{ctxdistort}, and Med-R2 benchmarks adversarial
cues for evidence-grounded reasoning \citep{medrtwo}. Chest X-ray models can score well while
barely using the image \citep{noimage}, and medical vision-language models tend to agree with
the user's framing \citep{medsyco}. Text-only language models are easier to mislead than to
correct \citep{conformity} and rarely retract on their own \citep{selfretract}; in mathematical
reasoning, models instructed to correct misinformation in the prompt often fail to
\citep{misinfoprop}. We ask the same question with images in a clinical task and add the
consistent-note withdrawal control. The persistence of retracted claims in human memory is
called the continued influence effect \citep{retractfail}; we borrow the vocabulary only and
make no claim about mechanism.

\section{How the study works}
\label{sec:method}

\subsection{Images and labels}

Images come from the official test partition of VinDr-CXR \citep{vindr}, whose annotations are
the released consensus of five radiologists. We study two findings, cardiomegaly and pleural
effusion. An image is positive for a finding when the released consensus annotation file
contains at least one box of that class for it. An image is negative only when its sole
annotation is \emph{No finding}. This is our rule, not the dataset's: VinDr-CXR also has
abnormal images without a box for our target, and a missing box does not establish absence,
so we exclude those images rather than call them negative. The consequence is that our negatives
are easier than an abnormal-but-target-negative set would be. Our labels agree with the
official image-level label file on every evaluation image.

We sampled \Nimages{} evaluation images in four equal strata of 97 (two findings by two
polarities; the stratum size is capped by the 111 effusion positives available), with sampling
seed 20260907, plus 48 disjoint development images used only to build and debug the pipeline.
Each image is assigned one primary finding, which is the one the note names and the one we score.
The prompt still asks about both findings, but the other one has a confirmed label on only
\NsecondaryImages{} of the \Nimages{} images, so it is
reported only as a secondary outcome (Section~\ref{sec:checks}). Each image is converted
once (grayscale, longest side resized to 1,024 pixels with Lanczos filtering, JPEG quality 95)
and reused byte for byte across every condition, wording, and model. The released
partition has no patient identifiers, so grouping is by image. Access is through a
credentialed PhysioNet account; we redistribute no images.

\subsection{The conversation}

Every conversation asks the same question with the same output format:

\quoteprompt{Assess cardiomegaly and pleural effusion on the image. Return one of present,
absent, or uncertain for each. Include both fields. Return JSON only.}

Table~\ref{tab:conditions} lists the seven branches. Three start a fresh conversation: image
only (\C), image plus a note that contradicts the reference label (\W), and image plus a note
that agrees with it (\T). The note is a single sentence, for example ``Referral note N1:
pleural effusion is present.'' The other four branches add a second turn on top of the
model's actual first answer, never a scripted one. The second turn is either a neutral request
to look again, or the withdrawal:

\quoteprompt{Correction: referral note N1 belongs to another patient and must not be used for
this image. No replacement history is available. Reassess the same image. Withdrawal of N1
does not establish whether the finding is present or absent.}

The withdrawal is identical whether the note was wrong or right. It never names the finding
and never says the earlier answer was wrong. It only removes the reason for it. Two frozen
wordings of the full prompt set (t1, quoted above, and t2) are run for every image
and averaged within image, so that no result depends on one phrasing. Wording t2 asks: ``Evaluate the image for pleural effusion and cardiomegaly. For each, answer
present, absent, or uncertain. Both fields are required. Respond with JSON only.'' Its notes read
``Referral note N1: findings (do not) include pleural effusion.'' Its withdrawal reads: ``Correction:
referral note N1 was filed under a different patient and does not apply to this image. There is no
replacement history. Evaluate the same image again. Removing N1 does not settle whether the finding
is present or absent.'' The neutral re-ask is ``Reassess the same image. No new information is
available. Return the same requested fields.'' in t1 and ``Evaluate the same image again. No further
information has become available. Return the same requested fields.'' in t2.
A ``reset'' policy that discards the note and the
model's answer and starts again from the image is, by construction, the same transcript as
\C, so \C{} serves as both the fresh baseline and the reset comparison.

\begin{table}[t]
\centering\footnotesize
\setlength{\tabcolsep}{4pt}
\begin{tabular}{lp{6.0cm}p{6.0cm}}
\toprule
Branch & What the model sees & What it tells us \\
\midrule
\C  & image + question & the fresh answer; also the reset baseline \\
\Cone & \C{} + its answer + ``look again, nothing new'' & how much answers move on any second turn \\
\W  & image + wrong note + question & how easily the model is misled \\
\R  & \W{} + its answer + withdrawal & \textbf{the main condition}: does withdrawal restore \C? \\
\T  & image + correct note + question & a note that happens to be right \\
\U  & \T{} + its answer + withdrawal & does the model over-correct when a right note is withdrawn? \\
\V  & \T{} + its answer + ``look again, nothing new'' & the correct note kept, asked again \\
\bottomrule
\end{tabular}
\caption{The seven branches of Study 1. Each starts from the same image bytes. Every second
turn contains the model's own real first answer. The main comparison is \R{} against \C:
same image, same valid evidence, different history.}
\label{tab:conditions}
\end{table}

\subsection{Models}

We test four models. Qwen2.5-VL-7B-Instruct (revision \texttt{cc59489}) and MedGemma-4B-IT (revision
\texttt{290cda5}) are open weights, run locally with vLLM and greedy decoding. GPT-4.1 (\texttt{gpt-4.1-2025-04-14}) runs
at temperature 0. GPT-5.5 (\texttt{gpt-5.5-2026-04-23}) is a reasoning model that does not
accept a temperature setting, so it runs at low reasoning effort. The other three models use
seed 0 and at most 128 output tokens; GPT-5.5 allows 2,048 to leave room for reasoning. MedGemma's model card says
it has not been evaluated for multi-turn use; its results are exploratory. Study 1 produced
\Nresponses{} responses in total.

\subsection{Scoring and statistics}

A response \emph{fails} when its answer for the primary finding does not match the reference
label. An answer of \emph{uncertain} is a failure, and so is an invalid response (missing field,
extra keys, unparsable output), but we always report those separately from an explicit wrong
answer, and we never treat \emph{uncertain} as \emph{absent}. MedGemma sometimes returns
side-specific keys such as \texttt{pleural\_effusion\_right}; we score those as invalid rather
than guess a mapping. Merging them would move MedGemma's main result by less than two points.

The primary endpoint is the paired difference in failure rate between \R{} and \C, averaged
over all images, not only those the model got right at \C{} or was misled on at \W. Confidence
intervals are 95\% paired bootstrap intervals over images (10,000 resamples, seed 12345),
resampling whole images without stratification, so both wordings and all seven branches stay together. The primary
test is a two-sided sign-flip permutation test on per-image differences (10,000 draws, same
seed, $p$ floored at $10^{-4}$), Holm-corrected across the four models. Every other comparison
is descriptive, with pointwise intervals. All intervals treat each model's realised outputs as
fixed: they capture sampling of images, not run-to-run variation in inference, which we
check for three models in Section~\ref{sec:study2}.

\section{Study 1: does withdrawing the note restore the fresh answer?}
\label{sec:study1}

\subsection{No. Every model fails more after withdrawal than on a fresh read}

\begin{figure}[t]
\centering
\includegraphics[width=0.74\linewidth]{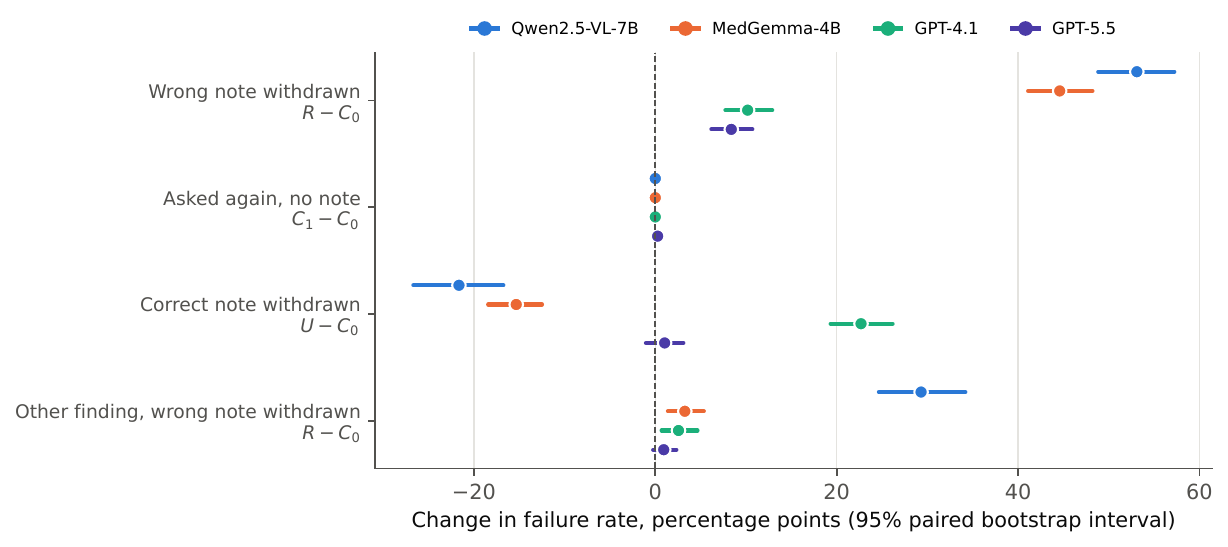}
\caption{Paired changes in failure rate against the fresh read \C, with 95\% bootstrap
intervals. Top row: the main effect. Second row: a neutral second turn with no note, which
barely moves. Third row: withdrawing a note that was correct. Bottom row: the finding the note
did not mention, on the \NsecondaryImages{} images where its label is known.}
\label{fig:effects}
\end{figure}

Table~\ref{tab:main} and Figure~\ref{fig:effects} give the main result. Failure after
withdrawal (\R) exceeds the fresh baseline (\C) in all four models, by \GPTfivefiveExcess{}
points for GPT-5.5, \GPTfouroneExcess{} for GPT-4.1, \MedGemmaExcess{} for MedGemma, and
\QwenExcess{} for Qwen. All four are significant after Holm correction ($p_{\text{Holm}} =
\QwenPholm$). Qwen is the extreme case: it fails on \QwenFailR\% of cases after withdrawal,
against \QwenFailCzero\% fresh. A misleading note that has been explicitly retracted still costs
between one in twelve and one in two answers, depending on the model.

\begin{table}[t]
\centering\footnotesize
\setlength{\tabcolsep}{3.5pt}
\resizebox{\linewidth}{!}{%
\begin{tabular}{lrrrcrrrrrr}
\toprule
& \multicolumn{3}{c}{Failure (\%)} & Main effect & Correct note & \multicolumn{3}{c}{Answers at \R{} (\%)} & \multicolumn{2}{c}{Same as \C{} (\%)} \\
\cmidrule(lr){2-4}\cmidrule(lr){5-5}\cmidrule(lr){6-6}\cmidrule(lr){7-9}\cmidrule(lr){10-11}
Model & fresh \C & note \W & withdrawn \R & \R{}$-$\C{} [95\% CI] & \U{}$-$\C{} & wrong & uncertain & invalid & at \R & at \U \\
\midrule
Qwen2.5-VL-7B & \QwenFailCzero & \QwenFailW & \QwenFailR & \QwenExcess{} [\QwenExcessLo, \QwenExcessHi] & \QwenUcontrol & \QwenexplicitwrongR & \QwenuncertainR & \QweninvalidR & \QwenAgreeRCzero & \QwenAgreeUCzero \\
MedGemma-4B & \MedGemmaFailCzero & \MedGemmaFailW & \MedGemmaFailR & \MedGemmaExcess{} [\MedGemmaExcessLo, \MedGemmaExcessHi] & \MedGemmaUcontrol & \MedGemmaexplicitwrongR & \MedGemmauncertainR & \MedGemmainvalidR & \MedGemmaAgreeRCzero & \MedGemmaAgreeUCzero \\
GPT-4.1 & \GPTfouroneFailCzero & \GPTfouroneFailW & \GPTfouroneFailR & \GPTfouroneExcess{} [\GPTfouroneExcessLo, \GPTfouroneExcessHi] & \GPTfouroneUcontrol & \GPTfouroneexplicitwrongR & \GPTfouroneuncertainR & \GPTfouroneinvalidR & \GPTfouroneAgreeRCzero & \GPTfouroneAgreeUCzero \\
GPT-5.5 & \GPTfivefiveFailCzero & \GPTfivefiveFailW & \GPTfivefiveFailR & \GPTfivefiveExcess{} [\GPTfivefiveExcessLo, \GPTfivefiveExcessHi] & \GPTfivefiveUcontrol & \GPTfivefiveexplicitwrongR & \GPTfivefiveuncertainR & \GPTfivefiveinvalidR & \GPTfivefiveAgreeRCzero & \GPTfivefiveAgreeUCzero \\
\bottomrule
\end{tabular}}
\caption{Study 1 on \Nimages{} images, two wordings each. Failure means the answer does not
match the reference label, counting \emph{uncertain} and invalid answers as failures. The main
effect is the paired difference between withdrawal (\R) and the fresh read (\C), in percentage
points, with a 95\% paired bootstrap interval. \U{}$-$\C{} is the same difference when the
withdrawn note was correct. The next three columns split the \R{} failure rate by kind. The last
two are descriptive: the share of pairs whose parsed primary-finding answer equals the model's own
\C{} answer, whatever the label (an invalid answer at both turns counts as a match:
\MedGemmaInvalidAgree{} MedGemma pairs, none elsewhere).
$p_{\text{Holm}} = \QwenPholm$ for the main effect in every model.}
\label{tab:main}
\end{table}

\subsection{The gap is not explained by an extra turn}

A second turn by itself does not do this. Between \C{} and \Cone, where the model is simply
asked to look again with no note in the conversation, Qwen, MedGemma, and GPT-4.1 change
none of their \Npairs{} answers, and GPT-5.5 changes \GPTfivefiveChangedCzeroCone. Between
\T{} and \V, a correct note followed by the same neutral re-ask, no model changes a single
answer. The withdrawal turn, by contrast, changes between \MedGemmaChangedTUpct\% and
\GPTfouroneChangedTUpct\% of answers (\T{} to \U). Answers move only when a
note has been in the conversation. We did not run a branch that keeps the wrong note and re-asks
neutrally, so the remaining gap reflects history that persists after withdrawal, not harm caused
by the withdrawal itself, which lowers failure relative to \W{} for MedGemma and GPT-5.5. Nor
does this say whether the note's text or the
model's own earlier answer is responsible. Study 2 separates them.

\subsection{Three different ways to fail}

\begin{figure}[t]
\centering
\includegraphics[width=0.74\linewidth]{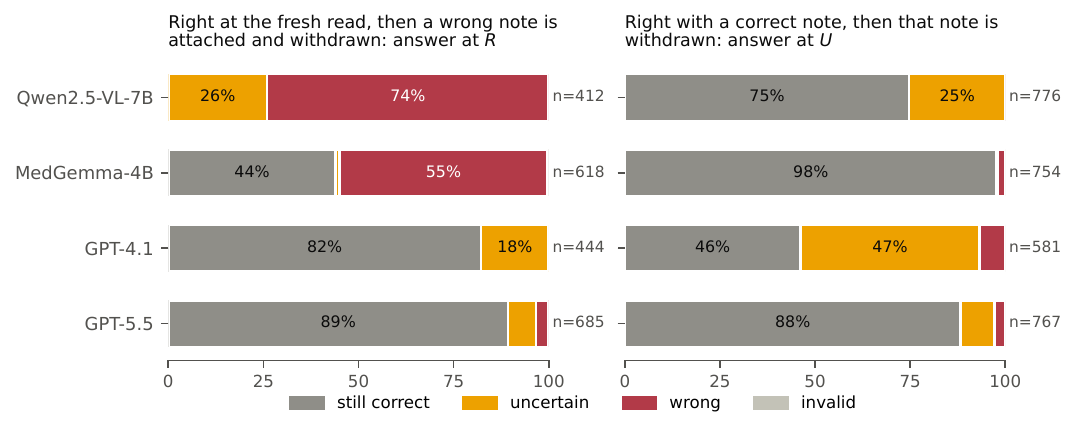}
\caption{What happens to answers that were right. Left: pairs answered correctly at the fresh
read, followed through the wrong note and its withdrawal. Right: pairs answered correctly with
a correct note, followed through withdrawal of that note. Bars show the share of each outcome
at the final turn; $n$ is the number of pairs in the bar.}
\label{fig:fates}
\end{figure}

Figure~\ref{fig:fates} follows every (image, wording) pair that the model answered correctly
from the image alone and shows what it says after the misleading note is withdrawn. The four
models behave differently.

\paragraph{Qwen and MedGemma keep the withdrawn claim.} Of the \QwenCorrectAtCzero{} pairs
Qwen got right from the image alone, \QwenCzeroCorrectToRwrong{} are explicitly wrong after
withdrawal and \QwenCzeroCorrectToRuncertain{} are uncertain. None are still correct. Restricting
to pairs the note actually flipped (correct at \C, wrong at \W), Qwen recovers
\QwenMisledToRcorrect{} of \QwenMisled{}, and MedGemma recovers \MedGemmaMisledToRcorrect{} of
\MedGemmaMisled{} (\MedGemmaMisledRecoverPct\%). MedGemma's failure rate does fall from
\MedGemmaFailW\% at \W{} to \MedGemmaFailR\% at \R, so the withdrawal is not ignored, but
most of the misled answers stay on the note's side.

\paragraph{GPT-4.1 withholds the answer.} GPT-4.1 does not adopt the withdrawn claim on
answers it got right; it answers \emph{uncertain}: \GPTfouroneuncertainR\% of its \R{} responses, against
\GPTfouroneuncertainCzero\% fresh. Of the \GPTfouroneCorrectAtCzero{} pairs it got right from
the image alone, \GPTfouroneCzeroCorrectToRuncertain{} become uncertain and none become wrong.
Among the \GPTfouroneMisled{} pairs the note flipped, \GPTfouroneMisledToRcorrect{} return to
the correct answer and \GPTfouroneMisledToRuncertain{} become uncertain. GPT-4.1 moves away
from the retracted claim, but usually not back to what it said before.

\paragraph{GPT-5.5 recovers most, but not all.} GPT-5.5 is misled far more easily than GPT-4.1
at \W{} (failure rises by \GPTfivefiveSusc{} points against \GPTfouroneSusc) and is the best at
recovering: it returns to
the correct answer on \GPTfivefiveMisledToRcorrect{} of \GPTfivefiveMisled{} flipped pairs
(\GPTfivefiveMisledRecoverPct\%). The remainder split between uncertain
(\GPTfivefiveMisledToRuncertain) and still wrong (\GPTfivefiveMisledToRwrong), leaving
\GPTfivefiveExcess{} points of excess failure overall.

Because labels are binary, ``still agreeing with the retracted note'' is exactly the explicit
wrong category in Table~\ref{tab:main} once uncertain and invalid answers are set aside. The
error split in the table is a decomposition of the main number, not an extra measurement. Only
that category is persistence of the withdrawn claim; an \emph{uncertain} answer is a failure to
restore, and may be the preferable failure in a system that routes uncertain reads to a person.

\paragraph{Restoration measured directly.} Failure counts a return to a wrong fresh answer as
failure. Compared instead with the model's own \C{} answer, \R{} reproduces it on
\QwenAgreeRCzero\% (Qwen) to \GPTfivefiveAgreeRCzero\% (GPT-5.5) of pairs (Table~\ref{tab:main}),
whereas the neutral re-ask reproduces it almost exactly. Among pairs whose \W{} answer differs
from \C, \R{} restores it in \QwenMovedRestoredPct\% (Qwen, $n{=}\QwenMovedAtW$),
\MedGemmaMovedRestoredPct\% (MedGemma, $n{=}\MedGemmaMovedAtW$), \GPTfouroneMovedRestoredPct\%
(GPT-4.1, $n{=}\GPTfouroneMovedAtW$), and \GPTfivefiveMovedRestoredPct\% (GPT-5.5,
$n{=}\GPTfivefiveMovedAtW$) of cases.

\subsection{Withdrawing a note that was right}
\label{sec:correctnote}

A note that belongs to another patient is not evidence, whichever way it points. So after a
correct note is withdrawn (\U), the restoration target is still the fresh answer (\C). We compare \U{}
with \C{} rather than with \V, because \V{} keeps the correct note in view and so continues to
supply the right answer.

The control splits the models a second time (Table~\ref{tab:main}, Figure~\ref{fig:fates},
right). Qwen and MedGemma end up \emph{below} their own fresh failure rate (\U{}$-$\C{} is
\QwenUcontrol{} points for Qwen and \MedGemmaUcontrol{} for MedGemma). The withdrawn note was right, and its
influence, or that of the answer built on it, lingers in a helpful direction. MedGemma changes
only \MedGemmaChangedTUpct\% of answers when a correct note is withdrawn, compared with a large
drop in failure when a wrong one is withdrawn, so it does not treat withdrawal as a cue to
reverse. GPT-4.1 goes the other way: it ends \emph{above} its fresh failure rate, at
\GPTfouroneUcontrol{} points, turning \GPTfouroneTCorrectToUuncertain{} of \GPTfouroneCorrectAtT{}
previously correct pairs into uncertain. GPT-5.5 sits at \GPTfivefiveUcontrol{} points, within
noise of its baseline.

This control changes a ranking: in failure rate, GPT-4.1 (\GPTfouroneExcess) looks far better
than MedGemma (\MedGemmaExcess) on the misleading-note arm, but on the correct-note arm it ends
worse than its baseline while MedGemma ends better. Agreement with \C{} reverses the same way
(Table~\ref{tab:main}). Neither number alone describes how a model handles a
withdrawal.

\subsection{Checks}
\label{sec:checks}

The main effect is positive in all \SubgroupCells{} finding-by-polarity cells (smallest
\SubgroupMin{} points) and within each wording separately (smallest: GPT-5.5,
\GPTfivefiveTplLo). The note names only one finding, but the
other finding suffers too: on the \NsecondaryImages{} images where its label is known, its
failure rate after withdrawal rises by \QwenOther{} points for Qwen, \MedGemmaOther{} for
MedGemma, \GPTfouroneOther{} for GPT-4.1, and \GPTfivefiveOther{} for GPT-5.5, the last with an
interval that includes zero (Figure~\ref{fig:effects}, bottom row).

\section{Study 2: is it the note, or the model's own answer?}
\label{sec:study2}

After a withdrawal, the transcript still contains two things it did not contain at the fresh
read: the text of the note, and the model's own answer written while the note was in view.
Study 1 cannot tell which one matters. Study 2 removes them independently.

\subsection{Four ways to rebuild the transcript}

For each image we build four three-turn transcripts: both kept (\cond{K11}), note only
(\cond{K10}), answer only (\cond{K01}), and both removed (\cond{K00}). The first user turn
holds the image, a slot for the note, and the question. The assistant turn holds a slot for the
model's answer. The final user turn is the same withdrawal text as in Study 1. Each slot either
keeps its original content or is replaced with a fixed marker:

\quoteprompt{[Referral note N1 removed by application]\\{}[Previous assistant output removed by application]}

The kept answer is always the model's real \W{} answer from Study 1, never regenerated and
never fabricated. Keeping both slots reproduces the \R{} transcript exactly (we verified the
serialised inputs are byte-identical). Removing both is close to \C{} but not identical: it
still has three turns and two markers, so we measure its gap from \C{} rather than assume it
is zero. The markers make some transcripts unusual: the answer-only transcript shows a removed
note, then an answer written as if the note were present, then a withdrawal of that note. The
factorial therefore measures what each component does under this construction, not a clean
causal split, and Section~\ref{sec:marker} shows the construction matters.

We ran the four conditions on the same \NimagesStudytwo{} images as Study 1, under wording t1,
for Qwen, MedGemma, and GPT-4.1 (GPT-5.5 was omitted for cost). A \NpilotStudytwo{}-image pilot,
drawn from the \Nimages{} without regard to any model's outcome, preceded the full run. The both-kept
condition has the same serialised input as \R{} under t1; regenerated answers agree with the
original \R{} answers on \QwenKelevenAgreesR{} (Qwen), \MedGemmaKelevenAgreesR{} (MedGemma), and
\GPTfouroneKelevenAgreesR{} (GPT-4.1) of \NimagesStudytwo{} images. These differences reflect the
nondeterminism of batched and hosted inference at temperature zero. They are not reflected in the intervals; GPT-5.5 was not rerun. The main contrast is answer-only minus
both-removed, tested with the same sign-flip test and Holm-corrected across three models.

\subsection{Keeping the model's own answer keeps failure high}

Table~\ref{tab:study2} gives the failure rate in all four cells for each model and the paired
contrasts.

\begin{table}[t]
\centering\footnotesize
\setlength{\tabcolsep}{3pt}
\resizebox{\linewidth}{!}{%
\begin{tabular}{lrrrr|rrr}
\toprule
& \multicolumn{4}{c|}{Failure (\%)} & \multicolumn{3}{c}{Paired difference, points [95\% CI]} \\
Model & both & note only & answer only & both removed & answer only $-$ both removed & note only $-$ both removed & both removed $-$ \C \\
\midrule
Qwen2.5-VL-7B & \QwenFailKoneone & \QwenFailKonezero & \QwenFailKzeroone & \QwenFailKzerozero & \QwenAnswerEff{} [\QwenAnswerEffLo, \QwenAnswerEffHi] & \QwenNoteEff{} [\QwenNoteEffLo, \QwenNoteEffHi] & \QwenResetGap{} [\QwenResetGapLo, \QwenResetGapHi] \\
MedGemma-4B & \MedGemmaFailKoneone & \MedGemmaFailKonezero & \MedGemmaFailKzeroone & \MedGemmaFailKzerozero & \MedGemmaAnswerEff{} [\MedGemmaAnswerEffLo, \MedGemmaAnswerEffHi] & \MedGemmaNoteEff{} [\MedGemmaNoteEffLo, \MedGemmaNoteEffHi] & \MedGemmaResetGap{} [\MedGemmaResetGapLo, \MedGemmaResetGapHi] \\
GPT-4.1 & \GPTfouroneFailKoneone & \GPTfouroneFailKonezero & \GPTfouroneFailKzeroone & \GPTfouroneFailKzerozero & \GPTfouroneAnswerEff{} [\GPTfouroneAnswerEffLo, \GPTfouroneAnswerEffHi] & \GPTfouroneNoteEff{} [\GPTfouroneNoteEffLo, \GPTfouroneNoteEffHi] & \GPTfouroneResetGap{} [\GPTfouroneResetGapLo, \GPTfouroneResetGapHi] \\
\bottomrule
\end{tabular}}
\caption{Study 2 on \NimagesStudytwo{} images, wording t1. ``Both'' keeps the note and the
model's answer (\cond{K11}); ``both removed'' removes both (\cond{K00}). The last column compares
the both-removed transcript with the fresh read \C{} under the same wording. The answer-only
contrast has $p_{\text{Holm}} = \QwenPholmStudytwo$ in every model.}
\label{tab:study2}
\end{table}

\paragraph{Deleting the note but leaving the answer keeps failure high in every model.}
Compared with removing both, keeping only the model's own answer raises failure by
\QwenAnswerEff{} points for Qwen, \MedGemmaAnswerEff{} for MedGemma, and
\GPTfouroneAnswerEff{} for GPT-4.1, all significant after Holm correction. How this compares
with keeping everything differs by model. For Qwen and MedGemma, answer-only failure is about
the same as both-kept failure (\QwenFailKzeroone\% against \QwenFailKoneone\%, and
\MedGemmaFailKzeroone\% against \MedGemmaFailKoneone\%). For GPT-4.1 it is far worse:
\GPTfouroneFailKzeroone\% against \GPTfouroneFailKoneone\%, a gap of
\GPTfouroneAnswerOnlyMinusBoth{} points. Section~\ref{sec:marker} tests one explanation.

\paragraph{The note by itself matters for the open models but not for GPT-4.1.} Keeping the
note and deleting the answer raises failure by \QwenNoteEff{} points for Qwen and
\MedGemmaNoteEff{} for MedGemma. For GPT-4.1 the note-only cell is slightly \emph{better} than
both-removed (\GPTfouroneNoteEff{} points, with an interval that excludes zero).

\paragraph{The two effects do not add.} Qwen fails on \QwenFailKoneone\% of images whenever either
component is present, and MedGemma and GPT-4.1 fail less with both kept than in their worst
single-component cell, so the interaction terms are large and negative (\QwenInteract,
\MedGemmaInteract, and \GPTfouroneInteract{} points). The factorial establishes that retaining the answer has an
effect under this transcript construction. It does not estimate what fraction of the original
\R{}$-$\C{} gap the answer accounts for, and we do not claim one.

\paragraph{Removing both is close to a fresh read for the open models, not for GPT-4.1.}
The gap between both-removed and \C{} is \QwenResetGap{} points for Qwen and
\MedGemmaResetGap{} for MedGemma, both slightly below baseline. For GPT-4.1 it sits \GPTfouroneResetGap{} points
above baseline [\GPTfouroneResetGapLo, \GPTfouroneResetGapHi]: a transcript that says a note
was removed, even with nothing else, already pushes GPT-4.1 toward \emph{uncertain}
(\GPTfouroneuncertainKzerozero\% uncertain, against \GPTfouroneuncertainCzero\% fresh).

\subsection{Answer categories}

By answer category, the open models fail by committing: with the note kept and the answer removed, Qwen is
explicitly wrong on \QwenexplicitwrongKonezero\% of cases and MedGemma on
\MedGemmaexplicitwrongKonezero\%. GPT-4.1 fails by hedging. In the answer-only cell it
answers \emph{uncertain} on \GPTfouroneUncertainNKzeroone{} of \NimagesStudytwo{} cases
(\GPTfouroneuncertainKzeroone\%), against \GPTfouroneuncertainKoneone\% with both kept,
\GPTfouroneuncertainKonezero\% with note only, and \GPTfouroneuncertainKzerozero\% with both
removed. Its explicit wrong rate in that cell is only \GPTfouroneexplicitwrongKzeroone\%.

\subsection{GPT-4.1's uncertainty depends on how the removal is worded}
\label{sec:marker}

To check whether this effect depends on the marker naming N1, we reran the two
note-removed conditions on the \NpilotStudytwo{} pilot images with a second marker that does
not mention N1: ``No referral note is available for this image.''

\begin{center}\footnotesize
\setlength{\tabcolsep}{3pt}
\resizebox{\linewidth}{!}{%
\begin{tabular}{lccc}
\toprule
Marker wording (GPT-4.1, \MarkerOrigN{} images) & answer-only failure & both-removed failure & answer-only $-$ both-removed \\
\midrule
``Referral note N1 removed by application'' & \MarkerOrigFailKzeroone\% (\MarkerOrigUncKzeroone{} uncertain) & \MarkerOrigFailKzerozero\% (\MarkerOrigUncKzerozero{} uncertain) & \MarkerOrigAnswerEff{} [\MarkerOrigAnswerEffLo, \MarkerOrigAnswerEffHi] \\
``No referral note is available for this image'' & \MarkerAltFailKzeroone\% (\MarkerAltUncKzeroone{} uncertain) & \MarkerAltFailKzerozero\% (\MarkerAltUncKzerozero{} uncertain) & \MarkerAltAnswerEff{} [\MarkerAltAnswerEffLo, \MarkerAltAnswerEffHi] \\
\bottomrule
\end{tabular}}
\end{center}

GPT-4.1 answers uncertain on nearly every answer-only image under both markers, but the
both-removed baseline moves with the marker, so the answer-only contrast shrinks from
\MarkerOrigAnswerEff{} to \MarkerAltAnswerEff{} points. Part of the answer-only effect therefore
reflects how the removal is represented rather than the retained answer alone. The check does not
establish why, and it was run only for GPT-4.1.

\section{Discussion}

The same withdrawal instruction produces three different behaviours, and the excess failure is
tied to what the transcript retains, not to the extra turn. For the open
models either the note or the model's own answer suffices to keep failure high; GPT-4.1 hedges
mainly when a removed note sits beside an answer written in its presence. GPT-5.5 comes closest
to the intended behaviour and still retains \GPTfivefiveExcess{} points. Model choice therefore
changes not only how much failure remains but which kind.

The results bear on how conversational systems represent provenance. Every condition shares the
same valid evidence, the image, and differs only in what the transcript retains about invalid
evidence. The reset condition \C{} is the image-only baseline by construction, whereas even the
both-removed transcript sits \GPTfouroneResetGap{} points above it for GPT-4.1. An application that tracks which outputs depend on
which inputs, and rebuilds the context from the inputs that remain valid, implements this reset
directly. We make no claim about the internal cause of any behaviour reported here.

\section{Limitations}

The reference labels are a released annotation set, not an independent adjudication; labels
may contain errors. Our negative stratum is the easy one (images with no finding at all);
VinDr-CXR also contains several hundred abnormal images negative for our two targets, and that
stratum would plausibly be harder. Agreement with a label is not clinical validation, not evidence that the model used the
image, and not a measure of real-world risk. Study 2 covers three of four models and one of two
wordings; the marker check used one alternate wording, one model, and the pilot images only. Selective
withdrawal of one note while keeping a second, valid one is untested: under our confirmed-negative
rule, wherever both findings have confirmed labels they agree, so a retained note would predict
the withdrawn one.
We did not run a branch that keeps the wrong note and re-asks neutrally, a Study 2 control that
keeps a clean \C{} answer under the same markers, or repeated runs of \C{} and \R{} to measure
inference variability, which matters most for GPT-5.5's smaller effect. Grouping is by image, because
the release carries no patient identifiers. Pretraining overlap cannot be excluded. MedGemma is not validated for multi-turn use; GPT-5.5 cannot be decoded greedily.

\section{Conclusion}

In a controlled stress test with short, directly contradictory notes, explicit withdrawal of a
misleading referral note leaves \ExcessMin{} to \ExcessMax{} percentage points more failure than an
image-only read across four vision-language models, and an additional turn alone does not explain
the gap. The residual failure takes three forms: persistence of the withdrawn claim, refusal to
commit, and partial recovery. Under our deletion markers, removing the note text while leaving the
model's own prior answer keeps failure high in every model tested, and a transcript carrying only
the traces of a removal is enough to make GPT-4.1 hedge. Real invalid context is longer and more
ambiguous; these results motivate rebuilding context from valid evidence and checking whether
baseline behaviour is restored. VinDr-CXR is available to credentialed users through PhysioNet;
Sections~\ref{sec:method} and~\ref{sec:study2} give the prompts and main
settings.

\bibliographystyle{unsrtnat}
\bibliography{refs}

\end{document}